\documentclass[graybox]{SNmult}

\usepackage{type1cm}
\usepackage{graphicx}
\usepackage[bottom]{footmisc}
\usepackage[T1]{fontenc}
\usepackage{newtxtext}
\usepackage[varvw]{newtxmath}
\usepackage{url}

\newcommand{\NUGP}{72}

\newcommand{\NOdy}{85}

\newcommand{\NQFT}{75}

\newcommand{\NTPB}{10}

\newcommand{\UGPNuclear}{21}
\newcommand{\UGPParticle}{24}
\newcommand{\UGPSpecRel}{26}
\newcommand{\UGPRelCosmo}{1}
\newcommand{\TPBCosmo}{4}
\newcommand{\TPBHET}{2}
\newcommand{\TPBOther}{4}

\newcommand{\VoteUnanimousRight}{96--98}

\newcommand{\CascCostRange}{33--61}

\begin{document}

\title*{Are Multiple AI Agents Smarter than One? Benchmarking Multi-Agent Systems in Theoretical Physics and Mathematics}
\titlerunning{Are Multiple AI Agents Smarter than One?}
\author{Andrius Tamo\v{s}i\={u}nas\orcidID{\text{0000-0003-2907-4575}}}
\institute{Andrius Tamo\v{s}i\={u}nas \at Institute of Theoretical Astrophysics, University of Oslo, P.O. Box 1029 Blindern,
N-0315 Oslo, Norway, \email{andrius.tamosiunas@astro.uio.no}}
\maketitle

\abstract{%
Multi-agent systems (MAS), which combine large language model (LLM) agents in roles such as \textit{solver} and \textit{critic}, are
a popular way to make LLMs more capable in science research, but whether they outperform a single
reasoning model, and at what cost, is an open question. We introduce MAS-Babel, an open-source library
of common multi-agent architectures, and use it to compare MAS with single models on benchmarks of theoretical physics (quantum field theory, high-energy physics and cosmology) and competition-level mathematics.
We generally find that MAS can outperform single models in many scenarios, but at a significant cost.
We also identify an MAS architecture, the \emph{agreement cascade}, which achieves performance comparable to the
best tested single model at \CascCostRange\% of its cost. Finally, a meta-analysis is performed to determine when and how
MAS make mistakes.
}

\keywords{Large language models $\cdot$ Multi-agent systems $\cdot$ AI for cosmology $\cdot$ AI for high-energy physics $\cdot$ AI for mathematics $\cdot$ AI benchmarks}

\section{Introduction}
\label{sec:intro}

Minsky's \emph{Society of Mind} argued that intelligence can emerge from many simple interacting agents
\cite{minsky1986,wooldridge2009}. LLMs have given this idea a practical form. Here an
\emph{agent} is an LLM given a role (e.g., a solver, a critic or a judge) and, optionally, access to tools such as a
code interpreter, while a \emph{multi-agent system} (MAS) is a set of such agents that exchange messages according to
a fixed protocol, which we call its \emph{design} or \emph{architecture}. Frameworks such as AutoGen
\cite{wu2023autogen} and CAMEL \cite{li2023camel} make such systems easy to build; common designs include
self-reflection \cite{madaan2023selfrefine}, peer review, debate \cite{du2024debate}, ensembles with a judge
\cite{wang2025moa}, self-consistency \cite{wang2022selfconsistency} and LLM cascades
\cite{chen2023frugalgpt,yue2024cascade}. MAS are also widely used in science, from hypothesis generation
\cite{gottweis2025coscientist} and automated research \cite{lu2024aiscientist,villaescusa2025denario} to
cosmological analysis \cite{laverick2024cmbagent,moss2025aicosmologist}.

When an MAS pays off is still an open question. AI critic agents, for example, work best with external
feedback, such as search engines or code execution \cite{kamoi2024,gou2024critic}. Furthermore, multi-agent gains
over individual agents are often negligible when both are given the same compute budget
\cite{pace2026,tran2026single}. Nonetheless, MAS can outperform individual agents in various scenarios
\cite{du2024debate,wang2025moa}, and in many scientific applications the extra cost is an acceptable price for
higher accuracy.

We therefore ask: \emph{with current reasoning models, which multi-agent architectures improve accuracy and at what cost?} We introduce MAS-Babel, an open-source library of multi-agent designs
(Sect.~\ref{sec:masbabel}), and compare MAS with single models on four benchmarks, described in Table~\ref{tab:benchmarks}.
We compare the performance of the chosen MAS architectures and also perform a meta-analysis to find when MAS make mistakes.

\section{Methods}
\label{sec:methods}

\subsection{MAS-Babel and multi-agent designs}
\label{sec:masbabel}\label{sec:configs}
MAS-Babel\footnote{\url{https://github.com/AndriusT/MAS-Babel} (MIT licence).} is an open-source Python library of
multi-agent designs for scientific applications, built on AutoGen 0.7.5 \cite{wu2023autogen}.
Rather than providing a fixed multi-agent setup, MAS-Babel provides a flexible framework for defining different
MAS architectures and combining them into a complete pipeline. This ranges from simple MAS architectures, such as
peer review, where a critic agent double-checks the output of the solver agent, to more complex setups,
such as a parallel ensemble of agents (see Table~\ref{tab:designs}). Each agent in a given MAS
setup can use a different LLM provider (OpenAI, Anthropic or Google).

In addition to the features outlined above, MAS-Babel also provides built-in functionality for logging,
token cost estimation and tool use by AI agents (e.g., Python interpreters for executing code). AutoGen
also provides the underlying functionality for executing prompts in parallel.

The MAS architectures currently implemented in MAS-Babel are listed in Table~\ref{tab:designs}. We
also list the two \emph{agreement cascades}, which gave the best accuracy-to-cost ratio of the architectures tested. In the MAS used for the results, every role (solver, critic,
adversary, judge and debaters) is played by Claude Haiku 5.5: a Haiku critic reviews a Haiku solver in peer review, a
Haiku adversary attacks it in adversarial review, and three Haiku agents debate; the mixed vote and debate use
Haiku, Luna and Haiku\footnote{Models used: \texttt{claude-haiku-5-5}, \texttt{claude-sonnet-5-5} and \texttt{claude-opus-5-5}
(Anthropic); \texttt{gpt-6-luna}, \texttt{gpt-4o-mini} and, as judge, \texttt{gpt-4o} (OpenAI);
\texttt{gemini-3.8-flash} and \texttt{gemini-3.5-flash-lite} (Google); queried between 24 November and
15 December 2026. Haiku, Sonnet, Opus, Luna, 4o-mini, Flash and Flash-Lite refer to these models throughout. The total API cost, including
development and testing, was about \$110.}.

\begin{table}[tb]
\caption{Designs in MAS-Babel (top) and the configurations evaluated in this paper (bottom)}
\label{tab:designs}
\small
\setlength{\tabcolsep}{3pt}
\begin{tabular}{p{3.0cm}p{8.7cm}}
\hline\noalign{\smallskip}
\textbf{Design} & \textbf{Description} \\
\noalign{\smallskip}\svhline\noalign{\smallskip}
Single AI agent & used as a baseline \\
Self-reflection & the model critiques and revises its own answer \cite{madaan2023selfrefine} \\
Peer review & a \textit{critic} checks the answer and asks for revisions until it approves \\
Adversarial review & a \textit{critic} tries to refute the answer over several rounds \\
Parallel ensemble & several agents answer; a \textit{judge} selects or combines the answers \cite{wang2025moa} \\
Debate & agents revise after reading each other's answers (one round only: a \textit{vote}) \\
\noalign{\smallskip}\hline\noalign{\smallskip}
Two-model cascade & agreement cascade: Haiku and Luna answer; if they agree the answer is kept, otherwise a stronger
model (Sonnet; Flash on QFT-Bench) answers \\
Self-agreement cascade & agreement cascade with one inexpensive model (Haiku) asked twice \\
\noalign{\smallskip}\hline\noalign{\smallskip}
\end{tabular}
\end{table}

\subsection{Benchmarks and scoring}
\label{sec:benchmarks}

We evaluate on four benchmarks, UGPhysics \cite{ugphysics2025}, Math Odyssey \cite{odyssey2024}, QFT-Bench
\cite{qftbench2026} and TPBench \cite{tpbench2025}, with problems ranging from competition-level mathematics and
undergraduate physics to quantum field theory, cosmology and high-energy theory (Table~\ref{tab:benchmarks}).
Below we illustrate two example problems from TPBench; the MAS-Babel GitHub repository provides further open-source
problems, the corresponding MAS solutions and examples of multi-agent reasoning.

\begingroup\setlength{\fboxsep}{5pt}
\begin{shaded}
\footnotesize
\setlength{\abovedisplayskip}{3pt}\setlength{\belowdisplayskip}{3pt}
\setlength{\abovedisplayshortskip}{2pt}\setlength{\belowdisplayshortskip}{3pt}
\noindent\textbf{Example Problem 1: Slow-roll inflation (difficulty level 3 of 5).} For the action
\[ S=\int dt\,a^3(t)\left\{\frac{1}{2}\dot{\phi}^2-V_0\exp\left[-\sqrt{\frac{2}{q}}\left(\frac{\phi}{M_P}\right)\right]\right\} \]
where $q$ and $V_0$ are constants, derive and solve (integrate) the equation of motion for the field $\phi$ assuming
slow-roll inflation and initial condition $\phi(t=0)=\phi_0$.

\vspace{4pt}
\noindent\textbf{Example Problem 2: Dark matter capture as a function of time (difficulty level 2 of 5).} Suppose $C$ is the capture rate of dark
matter in an astrophysical body. Let $C_A$ be the dark matter annihilation rate per effective volume. Then an
approximate Boltzmann equation governing the number $N$ of dark matter particles in the astrophysical body is
$dN/dt=C-C_AN^2$. If initially, $N(0)=0$, what is $N(t)$ as a function of time?
\end{shaded}
\endgroup

A small subset of development problems was also used to iteratively design and refine the prompts and agent setups;
these problems were not scored in the final analysis. PRL-Bench \cite{prlbench2026} was likewise used only for
development (it will be used in the forthcoming methodology paper \cite{tamosiunas2027}). QFT-Bench and TPBench are too
small to split, so all their problems are evaluated. Every configuration was run twice, and answers were scored automatically: by exact or numerical
match (UGPhysics: 1\% relative tolerance), by an LLM judge for symbolic answers (GPT-4o; Haiku for QFT-Bench) or,
for TPBench, by running the model's code against the reference answer. The author then checked every final verdict by hand
in a released per-problem ledger (shared in the GitHub repository). For complex symbolic expressions, SymPy \cite{meurer2017sympy} was used for verification.

\begin{table}[tb]
\caption{Benchmarks used in this work, including the topics, answer format and the number of evaluation problems $N$.
With only \NTPB\ public problems, TPBench contributed to Fig.~\ref{fig:frontier} but was left out of
Table~\ref{tab:results}. PRL-Bench was used only for development and is not part of the evaluation}
\label{tab:benchmarks}
\small
\setlength{\tabcolsep}{2pt}
\begin{tabular*}{\textwidth}{@{\extracolsep{\fill}}llll@{}}
\hline\noalign{\smallskip}
\textbf{Benchmark} & \textbf{Topics (number of problems)} & \textbf{Answer} & \multicolumn{1}{r}{$\boldsymbol{N}$} \\
\noalign{\smallskip}\svhline\noalign{\smallskip}
UGPhysics \cite{ugphysics2025} & relativity (\UGPSpecRel), particle (\UGPParticle), nuclear (\UGPNuclear),
cosmology (\UGPRelCosmo) & number & \NUGP \\
Math Odyssey \cite{odyssey2024} & competition-level subset (\NOdy) & number, expression & \NOdy \\
QFT-Bench \cite{qftbench2026} & quantum field theory (QED, SUSY, CFT, etc.) & expression & \NQFT \\
TPBench \cite{tpbench2025} & cosmology (\TPBCosmo), high-energy theory (\TPBHET), other (\TPBOther) & code & \NTPB \\
PRL-Bench \cite{prlbench2026} & research tasks (astrophysics, gravitation) & report & -- \\
\noalign{\smallskip}\hline\noalign{\smallskip}
\end{tabular*}
\end{table}

\section{Results}

\label{sec:results}

\begin{figure}[!t]
\centering
\includegraphics[width=0.7\textwidth]{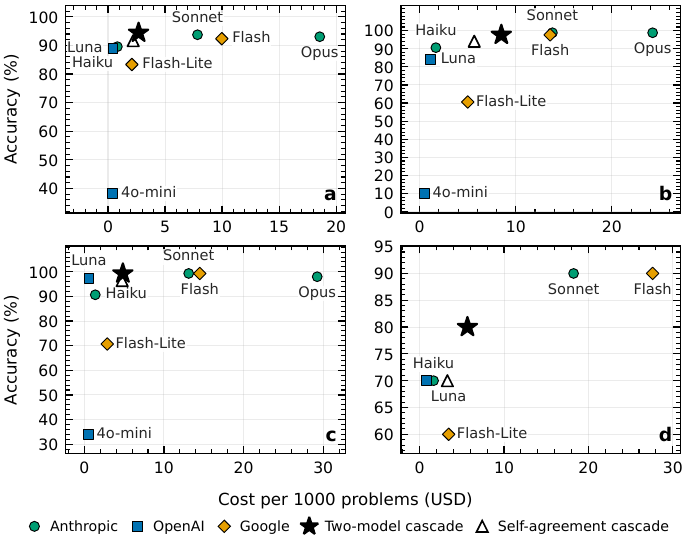}
\Description{Four scatter plots in a two-by-two grid, labelled a to d, of accuracy in percent against cost per
1000 problems in US dollars, for UGPhysics, Math Odyssey, QFT-Bench and TPBench. Labelled symbols are individual
models; the symbol shape and colour give the provider (green circles Anthropic, blue squares OpenAI, orange diamonds
Google). A black star marks the two-model cascade, in which two inexpensive models answer and a strong model is
consulted only when they disagree, and an open triangle marks the self-agreement cascade, in which one inexpensive
model is asked twice. In panels a to c the star lies at or near the
accuracy of the most accurate single model but at a lower cost; in panel d it lies between the inexpensive models
and the most accurate ones.}
\caption{Accuracy versus cost on \textbf{a} UGPhysics, \textbf{b} Math Odyssey, \textbf{c} QFT-Bench and
\textbf{d} TPBench. Star and triangle: two-model and self-agreement cascades (Table~\ref{tab:designs}). Model
versions: Sect.~\ref{sec:configs}}
\label{fig:frontier}
\end{figure}

In this work we performed three types of evaluation. First, we analysed individual reasoning models, as a
baseline for the multi-agent designs. Figure~\ref{fig:frontier} shows their performance against cost. We generally
find that individual models perform well, with some benchmarks solved almost perfectly (Math Odyssey and QFT-Bench).
Older models, however, struggle: Flash-Lite and 4o-mini perform significantly worse than the newer models, while
some newer models perform well, but at a much higher cost.

The second analysis studies the performance and cost of the MAS designs (Table~\ref{tab:results}). The key finding
is that MAS can outperform individual models in some cases, but at a higher cost. Interestingly, MAS can also hurt
performance, typically when a weak critic agent misguides the solver agent. The gains also depend
on the benchmark and are generally limited to a few percent (up to 6.7 percentage points on QFT-Bench). The exceptions are the
two-model and self-agreement cascades, where two weaker models (e.g., Haiku and Luna) answer and, only if their
answers disagree, the problem is passed to a stronger model (e.g., Sonnet). These setups outperform the individual
weaker models and match or nearly match the most powerful models at a fraction of the cost.

\begin{figure}[!t]
\centering
\includegraphics[width=0.85\textwidth]{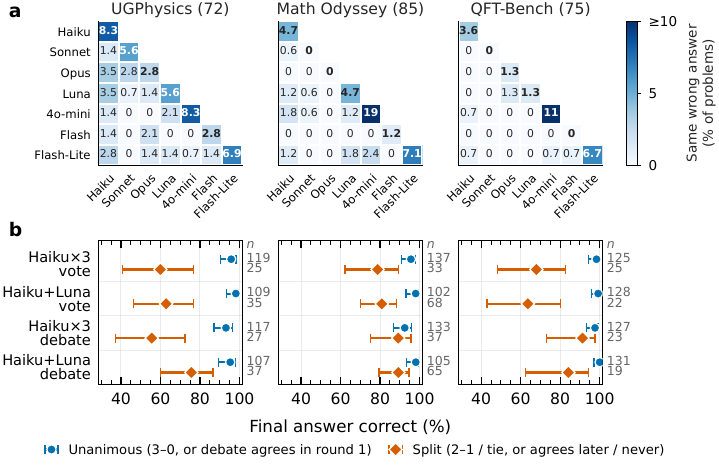}
\Description{Two rows of three panels, one column each for UGPhysics, Math Odyssey and QFT-Bench. Row a: triangular
heat maps with the same seven models (Haiku, Sonnet, Opus, Luna, 4o-mini, Flash, Flash-Lite) on both axes; each cell
gives the percentage of problems on which two runs give the same wrong answer, shaded from white (0) to dark blue (10
or more). Diagonal cells, the same model run twice, are mostly darker (up to 19 percent for 4o-mini) than the cells
for two different models, which are mostly below 3 percent. Row b: four designs on the vertical axis (Haiku
three-agent vote, Haiku plus Luna vote, Haiku three-agent debate, Haiku plus Luna debate) and the percentage of
correct final answers on the horizontal axis; blue circles show problems on which the agents agreed from the start
and orange diamonds problems on which they disagreed, with 95 percent intervals and the number of problems. The blue
circles lie near 95 to 100 percent; the orange diamonds lie lower, between about 55 and 90 percent.}
\caption{Agreement and shared errors. \textbf{a} Percentage of problems on which two runs give the same wrong answer
(diagonal: same model run twice). \textbf{b} Accuracy of MAS votes and debates by whether the agents agree from the start.
Error bars: 95\% Wilson intervals for the different numbers of problems $n$ (two runs pooled)}
\label{fig:shared}
\end{figure}

Lastly, to understand why the MAS cascades perform well, we analyse the patterns of agreement amongst the answers
(Fig.~\ref{fig:shared}). Figure~\ref{fig:shared}a compares pairs of single-model runs, while Fig.~\ref{fig:shared}b uses
the MAS debate design with three Haiku agents (or Haiku, Luna and Haiku), run for one round (a vote) or up to three (debate);
the agents first answer independently, so their agreement can be measured directly. We find that the same model tends to make the same mistakes, while two different models
rarely share them. MAS architectures built from identical models therefore rarely catch their
mistakes, while pairing two different models is more likely to correct them. In this sense, agreement is a proxy for
correctness: when the agents agree from the start, the answer is almost always correct (e.g., a 3--0 vote is correct
\VoteUnanimousRight\% of the time), while when they disagree this falls to around 55--90\%. These results shed light
on why the cascades improve accuracy while keeping the cost relatively low.

\begin{table}[tb]
\caption{Results of selected MAS designs compared with single Haiku and Sonnet runs. The accuracy is an average over two runs; the cost is a multiple of Haiku's cost. MAS designs as in Table~\ref{tab:designs}, with every agent played by Haiku unless stated otherwise; the cascades escalate to Sonnet (Flash on QFT-Bench)}
\label{tab:results}
\centering
\small
\setlength{\tabcolsep}{3pt}
\begin{tabular}{lrrrrrr}
\hline\noalign{\smallskip}
 & \multicolumn{2}{c}{\textbf{UGPhysics}} & \multicolumn{2}{c}{\textbf{Math Odyssey}} & \multicolumn{2}{c}{\textbf{QFT-Bench}} \\
 & \textbf{Acc.\ (\%)} & \textbf{Cost ($\boldsymbol{\times}$)} & \textbf{Acc.\ (\%)} & \textbf{Cost ($\boldsymbol{\times}$)} & \textbf{Acc.\ (\%)} & \textbf{Cost ($\boldsymbol{\times}$)} \\
\noalign{\smallskip}\svhline\noalign{\smallskip}
Haiku & 89.6 & 1.0 & 90.6 & 1.0 & 91.3 & 1.0 \\
\noalign{\smallskip}\hline\noalign{\smallskip}
Peer review & 88.9 & 2.0 & 88.8 & 1.5 & 91.3 & 1.8 \\
Parallel ensemble & 88.9 & 4.1 & 94.1 & 3.6 & 95.3 & 3.8 \\
Vote & 89.6 & 3.2 & 92.4 & 2.8 & 93.3 & 3.1 \\
Debate (Haiku + Luna) & 90.3 & 3.8 & 94.7 & 3.7 & 98.0 & 2.8 \\
\noalign{\smallskip}\hline\noalign{\smallskip}
Two-model cascade & \textbf{94.4} & 3.3 & 97.6 & 5.0 & \textbf{99.3} & 3.5 \\
Self-agreement cascade & 91.7 & 2.7 & 94.1 & 3.4 & 96.4 & 3.5 \\
\noalign{\smallskip}\hline\noalign{\smallskip}
Sonnet & 93.8 & 9.6 & \textbf{98.8} & 8.2 & \textbf{99.3} & 9.6 \\
\noalign{\smallskip}\hline\noalign{\smallskip}
\end{tabular}
\end{table}

\section{Discussion and conclusions}
\label{sec:conclusions}
In this work we have investigated the effectiveness of MAS in solving problems in physics and mathematics.
We investigated how MAS perform compared with individual AI models and studied the circumstances
under which MAS make mistakes. We demonstrated three key findings: i) MAS can outperform individual models in accuracy;
however, this depends on the benchmark and the specific models used; ii) specific MAS designs -- the two-model MAS cascade
and the self-agreement cascade -- generally perform just as well as the most powerful AI models considered (e.g., Sonnet) at a fraction
of the cost; iii) AI model agreement in an MAS setup is a statistically significant proxy for the correctness of the final answer.
These findings offer some important lessons on how to design effective MAS for problem-solving in science --
the mentioned MAS cascade setups have been implemented in MAS-Babel. Further technical details and new additions to the
code will be presented in the companion methodology paper \cite{tamosiunas2027}.

We should also note the limitations of the current study. The investigated benchmarks are relatively small
and are nearly solved by some of the newest AI models, limiting the room for MAS to demonstrate substantial improvements.
Moreover, due to financial constraints, our MAS designs mainly use Haiku agents; other model combinations will be explored in future work.
In addition, the results are statistically dependent on the number of runs of each model and the specifics of the prompt.
Ideally, future studies should consider larger and more diverse benchmarks and systematically evaluate the impact
of different prompts. Future studies should also investigate different types of benchmarks, e.g., scientific coding
and reproducing peer-reviewed publications.

\begin{acknowledgement}
A.T. is supported by the European Union's Horizon Europe research and innovation programme under the Marie
Sk\l odowska-Curie grant agreement No.~101126636. This work made use of the High Performance Computing Resource in
the Core Facility for Advanced Research Computing at Case Western Reserve University. A.T. thanks the ML4Astro participants for discussions.
\end{acknowledgement}

\ethics{Competing Interests}{The author has no conflicts of interest to declare.}

\ethics{Use of AI}{Claude Opus 5.5 (Anthropic) assisted with language editing and the analysis code. The author
reviewed all AI-assisted text and code and takes full responsibility for this paper.}

\bibliographystyle{spmpsci}
\bibliography{refs}

\end{document}